%% file: main.tex
\pdfoutput=1 
\documentclass[10pt,twocolumn,letterpaper]{article}

\usepackage{cvpr}
\input{preamble}
\definecolor{cvprblue}{rgb}{0.21,0.49,0.74}
\usepackage[pagebackref,breaklinks,colorlinks,allcolors=cvprblue]{hyperref}
\usepackage{booktabs}
\usepackage{subcaption}

\def\confName{CVPR}
\def\confYear{2027}

\title{FAKAN: Feature-Adaptive KAN with Conflict-Driven Spline Refinement for Domain-Incremental Learning}

\author{
Shivam Zample\\
Department of Mathematics and Computing\\
Indian Institute of Technology Ropar (IIT Ropar)
\and
Ashutosh Shrikant Zample\\
Department of Mathematical Sciences\\
Indian Institute of Science Education and Research Berhampur (IISER Berhampur)
\and
Deepti R. Bathula\\
Department of Computer Science and Engineering\\
Indian Institute of Technology Ropar (IIT Ropar)
}

\begin{document}
\maketitle

\input{sec/0_abstract}

\input{sec/1_intro}

\input{sec/2_related_work}

\input{sec/3_method}
\input{sec/4_experiments}

\input{sec/5_results}
\input{sec/6_conclusion}

\section*{LLM Usage Statement}
ChatGPT (OpenAI) and Claude (Anthropic) were used for language
editing, improving clarity, generating and updating plotting code,
and debugging experiment-running code. The core ideas, methodology,
and experiments were developed by the authors. AI tools assisted
in reviewing and verifying the implementation and presentation
of the work. The authors take full responsibility for the final paper.

{
    \small
    \bibliographystyle{ieeenat_fullname}
    \bibliography{main}
}

\end{document}

%% file: preamble.tex
\usepackage{amsmath,amssymb,booktabs,multirow}
\usepackage{amsthm}

\theoremstyle{plain}
\newtheorem{proposition}{Proposition}
\theoremstyle{remark}
\newtheorem{remark}{Remark}
\usepackage{float}



%% file: sec/0_abstract.tex
\begin{abstract}
Domain-incremental learning requires a model to acquire knowledge from a sequence of domains while retaining performance on previously observed domains. Parameter-efficient prompt-learning methods reduce the cost of adapting large pretrained vision transformers, but their classifier components can still face a stability--plasticity trade-off. We study this problem through the lens of additive spline classifiers and introduce FAKAN, a feature-adaptive Kolmogorov--Arnold network that allocates additional spline resolution to feature regions exhibiting evidence of domain-induced functional conflict. FAKAN compares the current classifier with a temporary probe adapted to the incoming domain, measures their per-feature functional disagreement, and weights this disagreement by the overlap between old- and new-domain feature distributions. A fixed refinement budget is then allocated to high-conflict dimensions and intervals. Knot insertion is initialized to preserve the represented function, while an anchoring penalty discourages unnecessary movement of coefficients outside the refined regions. We evaluate FAKAN with frozen ViT-B/16 features in domain-incremental settings, integrating it into L2P, DualPrompt, and CODA-Prompt. Relative to the second-best method, FAKAN reduces forgetting by an average of 11.6 on DomainNet and 2.6 on CDDB-LONG, while maintaining comparable average accuracy.

\end{abstract}

%% file: sec/1_intro.tex
\section{Introduction}

Modern vision systems often encounter data from domains that differ from their training data, such as images with new styles, acquisition conditions, or sources. Domain-incremental learning (DIL) studies how a model can adapt to a sequence of such domains while retaining its ability to recognize previously observed ones under a shared label space~\cite{delange2022survey}.

Large pretrained vision transformers (ViTs)~\cite{dosovitskiy2021vit} provide strong visual representations and have motivated parameter-efficient adaptation methods. Prompt-based approaches, including Learning to Prompt (L2P)~\cite{wang2022l2p}, DualPrompt~\cite{wang2022dualprompt}, and CODA-Prompt~\cite{smith2023codaprompt}, adapt these representations by learning a small number of prompt parameters. However, the classifier operating on the resulting features must also balance adaptation to incoming domains with the retention of previously learned decision functions.

Kolmogorov--Arnold networks (KANs)~\cite{liu2024kan} offer an alternative to conventional classifiers by representing transformations through learnable univariate functions, commonly parameterized using B-splines~\cite{deboor1978splines}. Their functional representation makes it possible to adjust classifier responses locally along individual feature dimensions. The Kolmogorov--Arnold Classifier (KAC)~\cite{hu2025kac} has demonstrated the potential of KAN-based classifiers for continual learning. However, replacing a conventional classifier with a KAN does not directly address where its functional capacity should be adapted as domains change. In particular, uniformly increasing spline resolution does not distinguish between regions that require adaptation and regions where changes could disrupt previously learned behavior.

This motivates a different question: \textbf{where should additional spline capacity be allocated to adapt to a new domain while preserving useful functions learned from previous domains?} We propose \textbf{FAKAN}, a feature-adaptive KAN classifier that addresses this question through distribution-conditioned functional conflict. At each domain transition, FAKAN trains a temporary probe on the incoming domain and compares its feature-wise functions with those of the current classifier. It weights their functional disagreement by the overlap between the old- and incoming-domain feature distributions, identifying regions where both domains have support and the classifier exhibits substantial disagreement. A fixed knot budget is then allocated to the selected feature dimensions and intervals.

FAKAN uses function-preserving B-spline knot insertion~\cite{boehm1976knot}, so refinement initially leaves the classifier's represented function unchanged. A support-aware anchoring penalty further discourages unnecessary changes to coefficients outside the refined regions. The temporary probe is used only to estimate functional conflict; its parameters are not transferred to the deployed classifier. The visual backbone remains frozen throughout.

Our contributions are:
\begin{itemize}
    \item We introduce FAKAN, a conflict-driven refinement strategy for additive spline classifiers that identifies where additional functional capacity is needed by jointly considering classifier disagreement and old/new-domain feature overlap.

    \item We combine conflict-guided knot allocation, function-preserving B-spline insertion, and support-aware anchoring to enable localized classifier adaptation while controlling changes to existing functions.

    \item We evaluate FAKAN with L2P, DualPrompt, and CODA-Prompt on DomainNet and CDDB-Long, and conduct controlled ablations to examine the effects of conflict estimation and knot placement.
\end{itemize}

%% file: sec/2_related_work.tex
\section{Related Work}

\paragraph{Domain-incremental learning.}
Continual learning studies how models learn from sequentially arriving data while limiting catastrophic forgetting~\cite{kirkpatrick2017ewc,delange2022survey}. Domain-incremental learning (DIL) considers the setting in which the label space remains fixed while the input distribution changes across successive domains. Existing approaches address this challenge through regularization~\cite{kirkpatrick2017ewc,li2018lwf}, replay, and knowledge consolidation. For example, CLUE~\cite{Cai_2022_ACCV} preserves previous knowledge by constraining feature-extractor distortion and changes in model outputs. DARE~\cite{jeeveswaran2024dare} reduces representation drift by gradually adapting incoming-domain representations toward the feature space of previously observed domains. More recently, DUCT~\cite{Zhou_2025_CVPR_DUCT} consolidates both representations and classifiers in pretrained-model-based DIL. These approaches primarily focus on preserving or consolidating learned representations and model parameters. In contrast, FAKAN investigates how the functional resolution of an additive classifier can be selectively increased in response to domain transitions.

\paragraph{Parameter-efficient visual adaptation.}
Prompt-learning methods adapt pretrained vision transformers~\cite{dosovitskiy2021vit} by optimizing a small number of prompt parameters rather than updating the full backbone. L2P~\cite{wang2022l2p} selects prompts from a learned pool, DualPrompt~\cite{wang2022dualprompt} separates general and expert prompts, and CODA-Prompt~\cite{smith2023codaprompt} uses decomposed attention-based prompts. S-Prompts~\cite{wang2022sprompt} specifically studies prompt-based adaptation in the domain-incremental setting by learning domain-associated prompts independently. These methods provide the adaptation frameworks in which we evaluate the classifier-side refinement studied here. Unlike prompt-based approaches that primarily modify the representation pathway, FAKAN focuses on the classifier operating on the resulting features.

\paragraph{Kolmogorov--Arnold networks and continual learning.}
KANs~\cite{liu2024kan} parameterize connections using learnable univariate functions, often represented by B-splines~\cite{deboor1978splines}. Related variants replace spline bases with radial basis functions for computational efficiency~\cite{li2024fastkan}. Recent studies have investigated the suitability of KANs for continual learning. Lee et al.~\cite{lee2025kanforget} show that KANs can also suffer from catastrophic forgetting, particularly in settings involving overlapping task features, indicating that spline-based parameterization alone does not guarantee continual stability. The Kolmogorov--Arnold Classifier (KAC)~\cite{hu2025kac} introduces a KAN-based classifier for continual learning and adopts radial basis functions to improve its compatibility with sequential learning. While KAC replaces the conventional classifier with a KAN-based architecture, FAKAN focuses on adapting the local resolution of B-spline classifier functions according to the functional conflict between successive domains.

\paragraph{Adaptive model expansion and spline refinement.}
Dynamic architecture methods increase model capacity as new tasks arrive. Dynamically Expandable Networks (DEN)~\cite{yoon2018den}, for example, selectively expand network capacity by adding units when required by incoming tasks. In spline approximation, adaptive knot-placement methods allocate knots nonuniformly according to approximation characteristics such as geometric curvature~\cite{li2005adaptiveknots}. Function-preserving knot insertion provides a principled way to refine a B-spline representation without initially changing the represented function~\cite{boehm1976knot}. FAKAN brings these ideas into domain-incremental classification: instead of expanding general network capacity or placing knots according to approximation error, it estimates distribution-conditioned functional conflict between the existing classifier and an incoming-domain probe. The estimated conflict guides the allocation of a fixed refinement budget, while support-aware anchoring discourages unnecessary changes to the existing classifier.

%% file: sec/3_method.tex

\section{Method}

\begin{figure*}[!t]
  \centering
  \includegraphics[width=\textwidth]{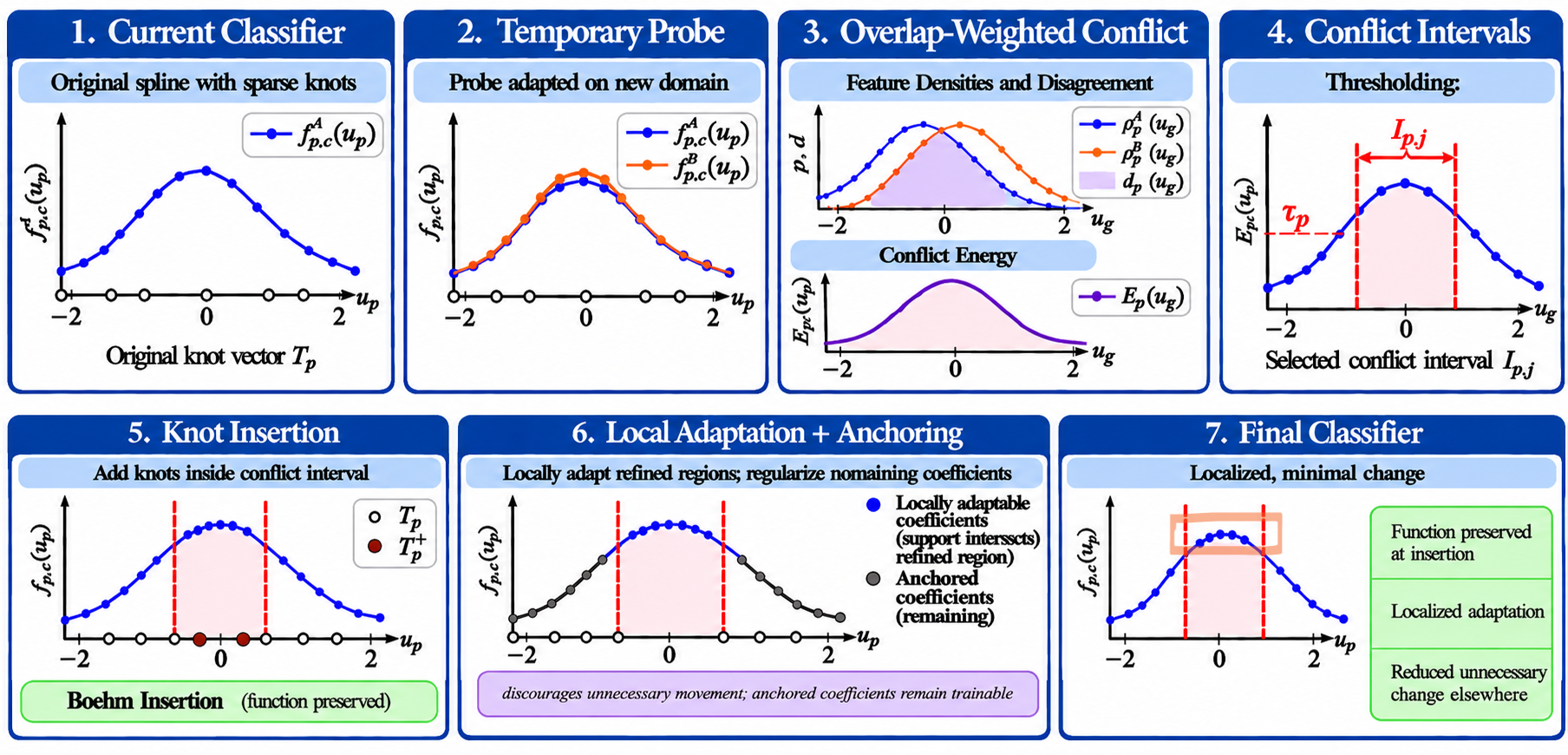}
  \caption{Overview of FAKAN. At a domain transition, a temporary probe is adapted on the incoming domain and compared with the current classifier to obtain functional disagreement. Disagreement is weighted by the overlap of the old- and new-domain feature densities to give a conflict energy, from which conflict intervals are selected by thresholding. Knots are inserted inside these intervals using Boehm insertion, which preserves the represented function. The classifier is then adapted locally, with support-aware anchoring on the remaining coefficients. The backbone remains frozen throughout.}
  \label{fig:fakan_overview}
\end{figure*}

\subsection{Frozen feature representation}
For an input image $x$, we extract a feature vector from a frozen ViT-B/16 and normalize it:
\begin{equation}
 u=\operatorname{clip}(\operatorname{LN}(\operatorname{ViT}(x)),-2,2),
 \qquad u\in[-2,2]^D,
\end{equation}
where $D=768$. The backbone is not updated during the classifier adaptation described below.

\subsection{Additive spline classifier}
For class $c$, the classifier logit is an additive function of the input dimensions:
\begin{equation}
 z_c(u)=\sum_{p=1}^{D} f_{p,c}(u_p)+b_c,
\end{equation}
where each univariate function is expanded in a B-spline basis,
\begin{equation}
 f_{p,c}(u_p)=\sum_i W_{c,p,i}B_i^{(p)}(u_p).
\end{equation}
The basis grid is shared across classes within a feature dimension, while coefficients are class-specific. We use cubic B-splines.

\subsection{Probe-based functional disagreement}
At a domain transition, let $W^A$ denote the current classifier coefficients. We create a temporary probe by copying the classifier and adapting the copy on the incoming-domain training data, yielding coefficients $W^B$. The probe estimates the functional changes that would be useful for the incoming domain; its parameters are not directly adopted by the deployed classifier.

For feature dimension $p$, class $c$, and evaluation point $u_g$, define
\begin{equation}
 \Delta_{p,c}(u_g)=f^B_{p,c}(u_g)-f^A_{p,c}(u_g).
\end{equation}
We remove the class-wise mean over the evaluation grid and aggregate across classes:
\begin{align}
 \widetilde{\Delta}_{p,c}(u_g)&=\Delta_{p,c}(u_g)-\frac{1}{N_{\mathrm{probe}}}\sum_{g'=1}^{N_{\mathrm{probe}}}\Delta_{p,c}(u_{g'}),\\
 d_p(u_g)&=\sqrt{\frac{1}{C}\sum_{c=1}^{C}\widetilde{\Delta}_{p,c}(u_g)^2}.
\end{align}
Here $C$ is the number of classes and $N_{\mathrm{probe}}$ is the number of evaluation points.

\subsection{Distribution-overlap-weighted conflict}
Let $\rho_p^A$ and $\rho_p^B$ denote estimates of the feature-value densities for the previously observed data and incoming domain, respectively. We define the pointwise conflict energy as
\begin{equation}
 E_p(u_g)=d_p(u_g)^2\rho_p^A(u_g)\rho_p^B(u_g).
\end{equation}
This weighting emphasizes disagreement in regions occupied by both distributions, rather than disagreement in regions that are exclusive to one domain. The dimension score is approximated by numerical integration:
\begin{equation}
 \begin{aligned}
 S_p&=\sum_{g=1}^{N_{\mathrm{probe}}}E_p(u_g)\,\Delta x,\\
 \Delta x&=\frac{4}{N_{\mathrm{probe}}}.
 \end{aligned}
\end{equation}
In the current implementation, the evaluation grid contains $N_{\mathrm{probe}}=2000$ points over $[-2,2]$.

\subsection{Conflict intervals and budget allocation}
For each dimension, we identify grid points whose energy exceeds a dimension-specific threshold,
\begin{align}
 \mu_p&=\operatorname{mean}_g(E_p(u_g)),\\
 \sigma_p&=\operatorname{std}_g(E_p(u_g)),\\
 \tau_p&=\mu_p+\kappa\,\sigma_p,
\end{align}
with $\kappa=1$ in the current configuration. Adjacent selected grid points are merged into contiguous conflict intervals. For interval $j$ in dimension $p$, its mass is
\begin{equation}
 m_{p,j}=\sum_{u_g\in I_{p,j}}E_p(u_g)\,\Delta x.
\end{equation}
We select the top-$k$ dimensions according to $S_p$ and distribute a fixed knot budget $B$ across their conflict intervals in proportion to interval mass. Integer allocations use a largest-remainder procedure. Knots are placed within the allocated intervals. If no interval is selected, the implementation uses a uniform fallback allocation.

\subsection{Function-preserving refinement and anchoring}
After selecting insertion locations, we refine the B-spline knot vectors. Knot insertion is initialized using the standard Boehm construction so that the represented spline function is preserved immediately after insertion. We do not initialize newly introduced degrees of freedom arbitrarily.

Let $W^*$ denote the coefficient tensor immediately after refinement. Coefficients whose basis support intersects a newly refined region are treated as locally adaptable. Other coefficients are anchored by a support-aware quadratic penalty:
\begin{equation}
 R(W)=\frac{\lambda}{2}
 \sum_c\sum_{p=1}^{D}
 \sum_{i\in\mathcal{O}_p}
 g_i\big(W[c,p,i]-W^*[c,p,i]\big)^2,
\end{equation}
where $\mathcal{O}_p$ indexes the anchored coefficients in dimension $p$,
and $g_i$ is the basis-function integral weight of the $i$-th refined
B-spline basis function, defined as
\[
g_i=\frac{t_{i+m}^{+}-t_i^{+}}{m}
=\int B_i^{(p),+}(u)\,du.
\]
The quantity $g_i$ represents the width of the support of the $i$-th
refined B-spline basis function divided by the spline order $m$,
where $t_i^{+}$ denotes the $i$-th knot of the refined knot vector
$\mathcal{T}_p^{+}$. The refined knot vector is obtained by inserting
knots in selected high-conflict intervals. Broader basis functions therefore receive a larger
weight and are anchored more strongly. The adaptation objective is
\begin{equation}
 \mathcal{L}=\mathcal{L}_{\mathrm{CE}}+R(W).
\end{equation}
Anchored coefficients remain trainable; the penalty discourages unnecessary movement rather than freezing them.

\begin{proposition}[Function preservation, quantitative localization, and anchoring]
\label{prop:refine}
Let
\[
f_{p,c}(u_p)=\sum_i W_{c,p,i}B_i^{(p)}(u_p),
\]
Let $\mathcal{T}_p$ denote the original knot vector, with
$\mathcal{T}_p^{+}$ denoting the refined knot vector introduced
previously in this section. Denote the union of the selected conflict
intervals in dimension $p$ by
\[
\mathcal{I}_p=\bigcup_j I_{p,j}.
\]
Let $W^*$ denote the coefficients immediately after function-preserving
knot insertion, and let $B_i^{(p),+}$ denote the corresponding refined
basis functions. Define the anchored index set by
\[
\mathcal{O}_p=
\left\{
i:\operatorname{supp}(B_i^{(p),+})
\cap \mathcal{I}_p^c\neq\varnothing
\right\}.
\]
Thus, every basis function whose support intersects the region outside
the selected conflict intervals is included in the anchored set.

Then the following properties hold:

\smallskip
\noindent\textbf{(a) Function-preserving refinement.}
If the refined coefficients $W^*$ are obtained by standard Boehm
knot insertion, then
\begin{equation}
\sum_i W_{c,p,i}B_i^{(p)}(u_p)
=
\sum_j W^*_{c,p,j}B_j^{(p),+}(u_p)
\label{eq:preserve}
\end{equation}
for all $u_p$ in the spline domain.

\smallskip
\noindent\textbf{(b) Quantitative localization of functional change.}
Let $\widehat W=W^*+\Delta W$ be the coefficients after adaptation,
and define
\[
\begin{aligned}
\widehat f_{p,c}(u_p)
&=\sum_i \widehat W_{c,p,i}B_i^{(p),+}(u_p),\\
f^*_{p,c}(u_p)
&=\sum_i W^*_{c,p,i}B_i^{(p),+}(u_p).
\end{aligned}
\]
Assume $\lambda>0$, $g_i>0$ for every $i\in\mathcal{O}_p$, and that
the adapted coefficients satisfy
\begin{equation}
\mathcal{J}(\widehat W)
\leq
\mathcal{J}(W^*)+\epsilon,
\qquad \epsilon\geq 0,
\label{eq:objective_bound}
\end{equation}
where
\[
\mathcal{J}(W)=\mathcal{L}_{\mathrm{CE}}(W)+R(W).
\]
Then, for every $u_p\notin\mathcal{I}_p$,
{\small
\begin{equation}
\boxed{\begin{aligned}
\left|\widehat f_{p,c}(u_p)-f^*_{p,c}(u_p)\right|
&\leq
\sqrt{\frac{2\big(\mathcal{L}_{\mathrm{CE}}(W^*)+\epsilon\big)}{\lambda}}
\\[-2pt]
&\quad\times
\left(\sum_{i\in\mathcal{O}_p}
\frac{\big(B_i^{(p),+}(u_p)\big)^2}{g_i}\right)^{1/2}.
\end{aligned}}
\label{eq:localization_bound}
\end{equation}
}

\smallskip
\noindent\textbf{(c) Support-aware anchoring.}
For $\lambda>0$ and $g_i\geq 0$, the anchoring penalty satisfies
$R(W)\geq 0$. For every anchored coefficient,
\begin{equation}
\frac{\partial R(W)}{\partial W[c,p,i]}
=
\lambda g_i\big(W[c,p,i]-W^*[c,p,i]\big),
\qquad i\in\mathcal{O}_p.
\label{eq:anchorgrad}
\end{equation}
Consequently, whenever $g_i>0$, the regularization gradient acts
toward the post-refinement reference $W^*[c,p,i]$, discouraging
unnecessary displacement from it.
\end{proposition}

\begin{proof}
\emph{(a)} Standard Boehm knot insertion preserves the represented
spline function, giving Eq.~\eqref{eq:preserve}.

\emph{(b)} Since $R(W^*)=0$, the objective bound and
nonnegativity of cross-entropy imply
\[
R(\widehat W)\leq
\mathcal{L}_{\mathrm{CE}}(W^*)+\epsilon.
\]
Using the definition of $R$ and nonnegativity of its terms,
for any fixed $p$ and $c$,
\[
\sum_{i\in\mathcal{O}_p}g_i(\Delta W_{c,p,i})^2
\leq
\frac{2(\mathcal{L}_{\mathrm{CE}}(W^*)+\epsilon)}{\lambda}.
\]
For $u_p\notin\mathcal{I}_p$, every basis function nonzero at
$u_p$ belongs to $\mathcal{O}_p$. Hence,
\[
\widehat f_{p,c}(u_p)-f^*_{p,c}(u_p)
=
\sum_{i\in\mathcal{O}_p}
\Delta W_{c,p,i}B_i^{(p),+}(u_p).
\]
Applying weighted Cauchy--Schwarz and the preceding bound
directly yields Eq.~\eqref{eq:localization_bound}.

\emph{(c)} Since $R(W)$ is a sum of nonnegative weighted squares,
$R(W)\geq0$. Differentiation gives
\[
\frac{\partial R(W)}{\partial W[c,p,i]}
=
\lambda g_i(W[c,p,i]-W^*[c,p,i]),
\]
which is Eq.~\eqref{eq:anchorgrad}. For $g_i>0$, the
gradient-descent update acts toward $W^*[c,p,i]$.
\end{proof}

\begin{remark}
Together, these properties establish a principled form of localized
adaptation. Boehm insertion preserves the represented function at the
refinement step, while support-aware anchoring quantitatively controls
subsequent functional changes outside the selected conflict intervals.
This allows FAKAN to concentrate its adaptive capacity in regions of
high domain conflict while keeping updates elsewhere controlled.
\end{remark}

\subsection{Transition procedure}
At each incoming domain, FAKAN (1) extracts old- and new-domain feature statistics, (2) trains a temporary probe, (3) evaluates functional disagreement, (4) identifies overlap-weighted conflict intervals, (5) allocates the refinement budget and inserts knots, and (6) adapts the classifier using cross-entropy and anchoring. The backbone remains frozen throughout.

%% file: sec/4_experiments.tex
\section{Experiments}
\label{sec:experiments}

\subsection{Benchmarks and Protocol}

We evaluate FAKAN in the domain-incremental learning (DIL) setting
using two benchmarks. \textbf{DomainNet}~\cite{peng2019domainnet}
contains six domains in the following order: real, quickdraw,
painting, sketch, infograph, and clipart. We use the $345$ classes
shared across all domains and follow the official train/test splits. \textbf{CDDB-Long}~\cite{li2023cddb} is the long-track setting of the
Continual Deepfake Detection Benchmark. It contains twelve domains,
ordered as follows: gaugan, biggan, wild, whichfaceisreal, san, crn,
imle, cyclegan, deepfake, glow, stargan\_gf, and stylegan. All domains
share the same binary ($2$-way) classifier. For both benchmarks, we train on the current domain and evaluate on the test sets of all domains learned up to that point.

\subsection{Backbone and Compared Methods}

All methods use a frozen ViT-B/16 backbone pretrained on
ImageNet-21k, which produces $768$-dimensional features. The features
are LayerNorm-normalized and clamped to $[-2,2]$ before being passed
to the classifier heads (Sec.~3). We evaluate two settings. In the \emph{prompt-based} setting (Sec.~\ref{sec:full-matrix}), each classifier head is combined with L2P, DualPrompt, or CODA-Prompt. In the \emph{controlled} setting (Sec.~\ref{sec:ablation}), no prompts are used, and only the classifier head is adapted.

We compare six classifier heads: \textbf{Linear}, \textbf{MLP},
\textbf{KAN}, \textbf{KAC}, \textbf{FAKAN-32}, and
\textbf{FAKAN-64}, corresponding to knot budgets of $32$ and $64$.
The MLP uses one hidden layer, with width $1428$ for DomainNet and
$14$ for CDDB-Long, chosen to match the parameter count of the
spline-based heads. KAN uses a B-spline head with $g=6$ bases per
input dimension, while KAC uses a radial-basis KAN head with $6$
grid centers per dimension. Linear serves as a lightweight baseline.

\paragraph{FAKAN configuration.}
FAKAN uses cubic B-splines (order 4) with $K_0=3$ interior knots,
giving 7 bases per dimension over $[-2,2]$. At each domain boundary,
a temporary probe is obtained by fine-tuning a copy of the current head
for 8 epochs at a learning rate of $10^{-3}$, with prompts and backbone
fixed. Functional disagreement is evaluated at $N_{\mathrm{probe}}=2000$
grid points, and feature-density overlap is estimated using 200 bins
per dimension.

\paragraph{Density estimation.}
For each feature dimension, $\rho_p^A$ and $\rho_p^B$ are estimated
using normalized histograms over $[-2,2]$ with 200 bins and no
smoothing. The histograms are linearly interpolated to the 2000
probe-grid points used in Eq.~(7). The old-domain density uses features
from all previously observed domains, while the incoming-domain density
uses features from the incoming domain.

We select the top-$k$ conflict dimensions ($k=32$ by default) and
allocate a fixed knot budget across their conflict intervals in
proportion to interval mass. Knots are inserted using
function-preserving Boehm insertion, followed by a Gram-weighted
quadratic anchoring penalty on coefficients outside the refined
support. The anchoring strength $\lambda$ is treated as a
hyperparameter and specified separately for each dataset and
experimental setting. Conflict intervals are selected using
$\tau_p=\mu_p+\sigma_p$.

The budget $B$ denotes the total number of knots inserted per
transition, not per dimension, and remains fixed across transitions.
For $N$ domains and $C$ classes, this adds exactly
$B(N-1)C$ parameters.

\paragraph{Prompt configurations.}
L2P uses a pool of $30$ prompts, each of length $20$. DualPrompt
uses one expert prompt per domain, with a pool size of $6$ for
DomainNet and $12$ for CDDB-Long, an expert-prompt length of $20$,
and a general-prompt length of $6$. CODA-Prompt uses $100$ prompt
components of length $8$. FAKAN's conflict detection and anchoring
are applied exclusively to the classifier head across all prompt
methods.

\paragraph{Training.}
All configurations are trained for $10$ epochs per domain using
Adam with a learning rate of $10^{-3}$, zero weight decay, and a
cosine learning-rate schedule. Following refinement, the prompts
and classifier head are trained jointly. Both the controlled
ablation and prompt-based experiments are averaged over $3$
random seeds.

\subsection{Evaluation Metrics}

Let $A_{t,j}$ denote the accuracy on domain $j$ after training
through domain $t$, where $T$ is the total number of domains.
We report plasticity, final accuracy, and forgetting.

\emph{Plasticity} is the accuracy immediately after learning a
domain, given by $A_{j,j}$.

\emph{Final accuracy} (ACC) is the mean accuracy across all domains
after the final training stage:
\[
\mathrm{ACC} =
\frac{1}{T}\sum_{j=1}^{T} A_{T,j}.
\]

\emph{Forgetting} (FGT) measures the average drop from the best
accuracy achieved on each domain to its final accuracy:
\[
\mathrm{FGT} =
\frac{1}{T-1}
\sum_{j=1}^{T-1}
\left(
\max_{t\in\{j,\dots,T\}} A_{t,j}
-
A_{T,j}
\right).
\]
The final domain is excluded because it has no subsequent training
stage. Lower FGT indicates less forgetting.

We also report classifier parameter counts and additional
parameters where relevant.

%% file: sec/5_results.tex
\section{Results and Discussion}
\label{sec:results}

\subsection{Main Results}
\label{sec:full-matrix}

We evaluate five classifier heads---Linear, MLP, KAN, KAC, and
FAKAN (knot budget $32$)---with three prompt-based continual learners
(L2P, DualPrompt, CODA-Prompt) on DomainNet ($6$ domains) and
CDDB-Long ($12$ domains). KAN and KAC have identical head sizes
($1.59$M on DomainNet and $9.2$k on CDDB-Long), while FAKAN adds
a small number of spline coefficients ($1.65$M and $9.9$k,
respectively). Linear and MLP serve as reference baselines.
Table~\ref{tab:results-main} reports final average accuracy (ACC),
peak-drop forgetting (FGT), and head parameters.

\begin{table}[h]
\centering
\caption{Results averaged over $3$ random seeds. ACC ($\uparrow$) and peak-drop FGT ($\downarrow$). ``Params'' is the classifier-head parameter count; MLP, KAN, KAC and FAKAN are parameter-matched, while Linear is the standard lightweight head ($\sim\!6\times$ smaller).}
\label{tab:results-main}
\footnotesize
\setlength{\tabcolsep}{2pt}

\begin{subtable}{\linewidth}
\centering
\caption{DomainNet ($6$ domains)}
\label{tab:matrix-dn}

\begin{tabular}{lccccccc}
\toprule
& & \multicolumn{2}{c}{L2P}
& \multicolumn{2}{c}{DualPrompt}
& \multicolumn{2}{c}{CODA-Prompt} \\
\cmidrule(lr){3-4} \cmidrule(lr){5-6} \cmidrule(lr){7-8}
Head & Params & ACC & FGT & ACC & FGT & ACC & FGT \\
\midrule
Linear   & 0.27\,M & 47.40 & 23.98 & 49.13 & 24.12 & 52.32 & 23.37 \\
MLP      & 1.59\,M & 43.53 & 21.43 & 39.20 & 29.53 & 48.64 & 23.74 \\
KAN      & 1.59\,M & \textbf{50.72} & \underline{20.91} & 40.87 & 29.00 & 49.65 & \underline{20.90} \\
KAC      & 1.59\,M & \underline{49.22} & 21.68 & \underline{49.02} & \underline{23.18} & \underline{51.23} & 22.72 \\
FAKAN-32 & 1.65\,M & 48.67 & \textbf{8.97} & \textbf{50.16} & \textbf{9.61} & \textbf{54.21} & \textbf{11.67} \\
\bottomrule
\end{tabular}
\end{subtable}

\vspace{0.8em}

\begin{subtable}{\linewidth}
\centering
\caption{CDDB-Long ($12$ domains)}
\label{tab:matrix-cddb}

\begin{tabular}{lccccccc}
\toprule
& & \multicolumn{2}{c}{L2P} & \multicolumn{2}{c}{DualPrompt} & \multicolumn{2}{c}{CODA-Prompt} \\
\cmidrule(lr){3-4} \cmidrule(lr){5-6} \cmidrule(lr){7-8}
Head & Params & ACC & FGT & ACC & FGT & ACC & FGT \\
\midrule
Linear   & 1.5\,k  & 64.24 & 25.31 & 69.85 & 20.48 & \textbf{80.90} & \underline{11.89} \\
MLP      & 10.8\,k & 63.51 & 27.07 & 71.47 & 19.34 & 78.31 & 15.03 \\
KAN      & 9.2\,k  & \underline{64.93} & \underline{23.10} & \textbf{75.38} & \textbf{13.36} & 78.62 & 13.08 \\
KAC      & 9.2\,k  & 64.29 & 23.59 & \underline{72.86} & 16.59 & 79.43 & 12.52 \\
FAKAN-32 & 9.9\,k  & \textbf{66.09} & \textbf{18.08} & 72.68 & \underline{14.89} & \underline{79.78} & \textbf{8.36} \\
\bottomrule
\end{tabular}
\end{subtable}

\end{table}

\begin{figure}[h]
\centering
\includegraphics[width=\linewidth]{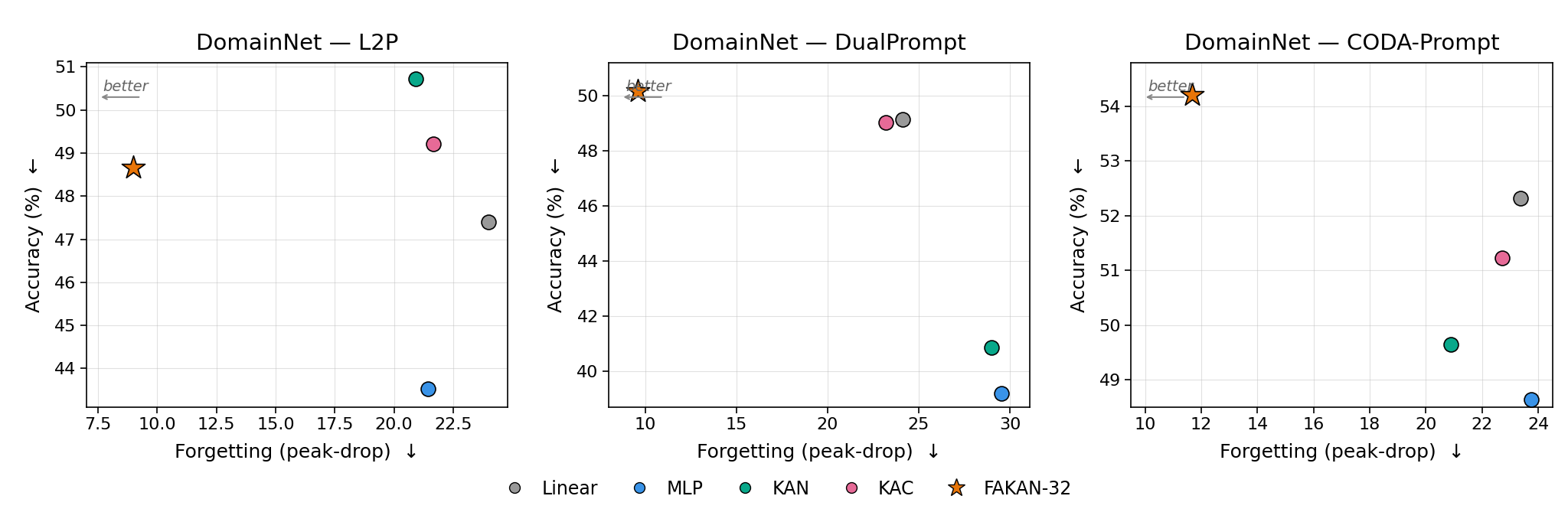}%
\\[4pt]
\includegraphics[width=\linewidth]{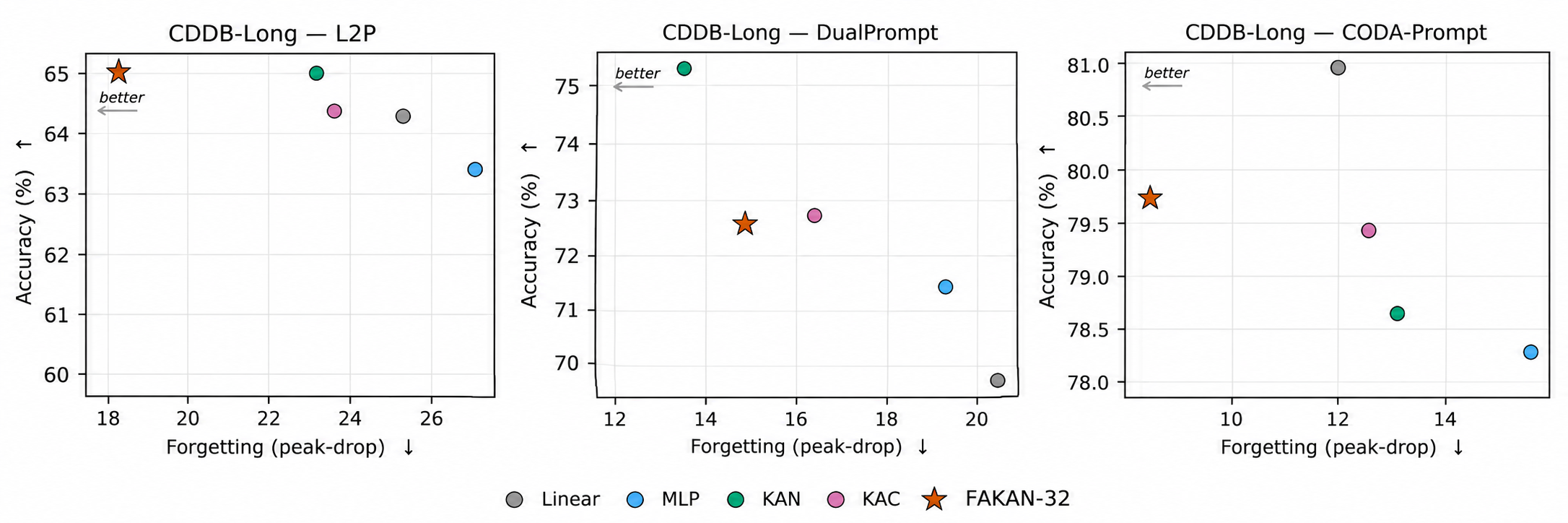}
\caption{\textbf{Accuracy versus forgetting for every classifier head.}
Top row: DomainNet (L2P, DualPrompt, CODA-Prompt). Bottom row: CDDB-Long
(L2P, DualPrompt,CODA-Prompt). Each point is one head. The horizontal axis is forgetting
(lower is better) and the vertical axis is final average accuracy (higher is better),
so the best place to be is the upper-left corner. FAKAN-32 (stars) achieves
the lowest forgetting in all three DomainNet settings and in CDDB-Long with
L2P and CODA-Prompt. With CDDB-Long DualPrompt, it remains competitive,
with KAN achieving slightly lower forgetting.}
\label{fig:tradeoff}
\end{figure}

\begin{figure}[h]
\centering
\includegraphics[width=\linewidth]{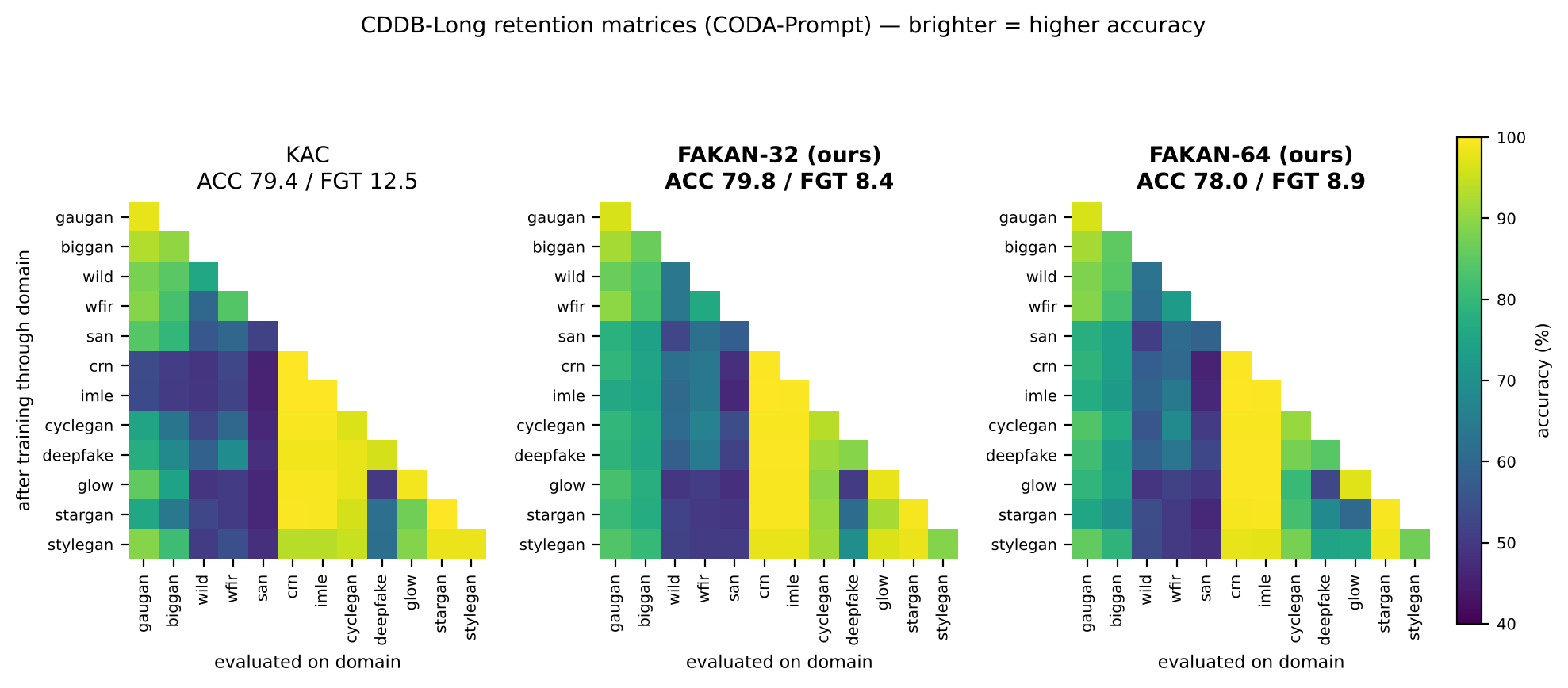}
\caption{\textbf{Per-domain accuracy over the CDDB-Long sequence (CODA-Prompt).}
Left to right: KAC, FAKAN-32 and FAKAN-64. Row $t$ is the model after it
has finished learning domain $t$, and column $j$ is its accuracy on domain $j$;
brighter means higher accuracy. Reading down a single column shows whether that
domain is kept or forgotten as training continues on later domains. The FAKAN-32
panel keeps the earliest domains (left columns) brighter than KAC, matching its
lower forgetting in Table~\ref{tab:matrix-cddb}; KAC is brighter only on the most
recently learned domains (lower-right), which is where its higher average accuracy
comes from.}
\label{fig:cddb-heatmap}
\end{figure}

\paragraph{Forgetting reduction.}
FAKAN-32 achieves the lowest peak-drop forgetting in five of the six
dataset--learner settings. On DomainNet, its FGT is $8.97$, $9.61$,
and $11.67$ with L2P, DualPrompt, and CODA-Prompt, respectively.
On CDDB-Long, it achieves the lowest FGT with L2P ($18.08$) and
CODA-Prompt ($8.36$). The only exception is CDDB-Long with DualPrompt,
where KAN achieves lower forgetting ($13.36$ vs.\ $14.89$).

\paragraph{Accuracy and retention trade-off.}
FAKAN-32 also achieves competitive final accuracy. On DomainNet, it
attains the highest ACC with DualPrompt ($50.16\%$) and CODA-Prompt
($54.21\%$), while trailing KAN by approximately $2.1$ points with
L2P. On CDDB-Long, it achieves the highest ACC with L2P ($66.09\%$)
and trails the strongest head by $2.7$ points with DualPrompt and
$1.1$ points with CODA-Prompt. The DualPrompt setting is the only
case where FAKAN improves neither metric: KAN achieves both higher
accuracy ($75.38\%$ vs.\ $72.68\%$) and lower forgetting
($13.36$ vs.\ $14.89$). Overall, FAKAN provides a favorable
accuracy--retention balance, with particularly consistent forgetting
reductions.

\begin{figure*}[t]
\centering
\includegraphics[width=0.32\textwidth]{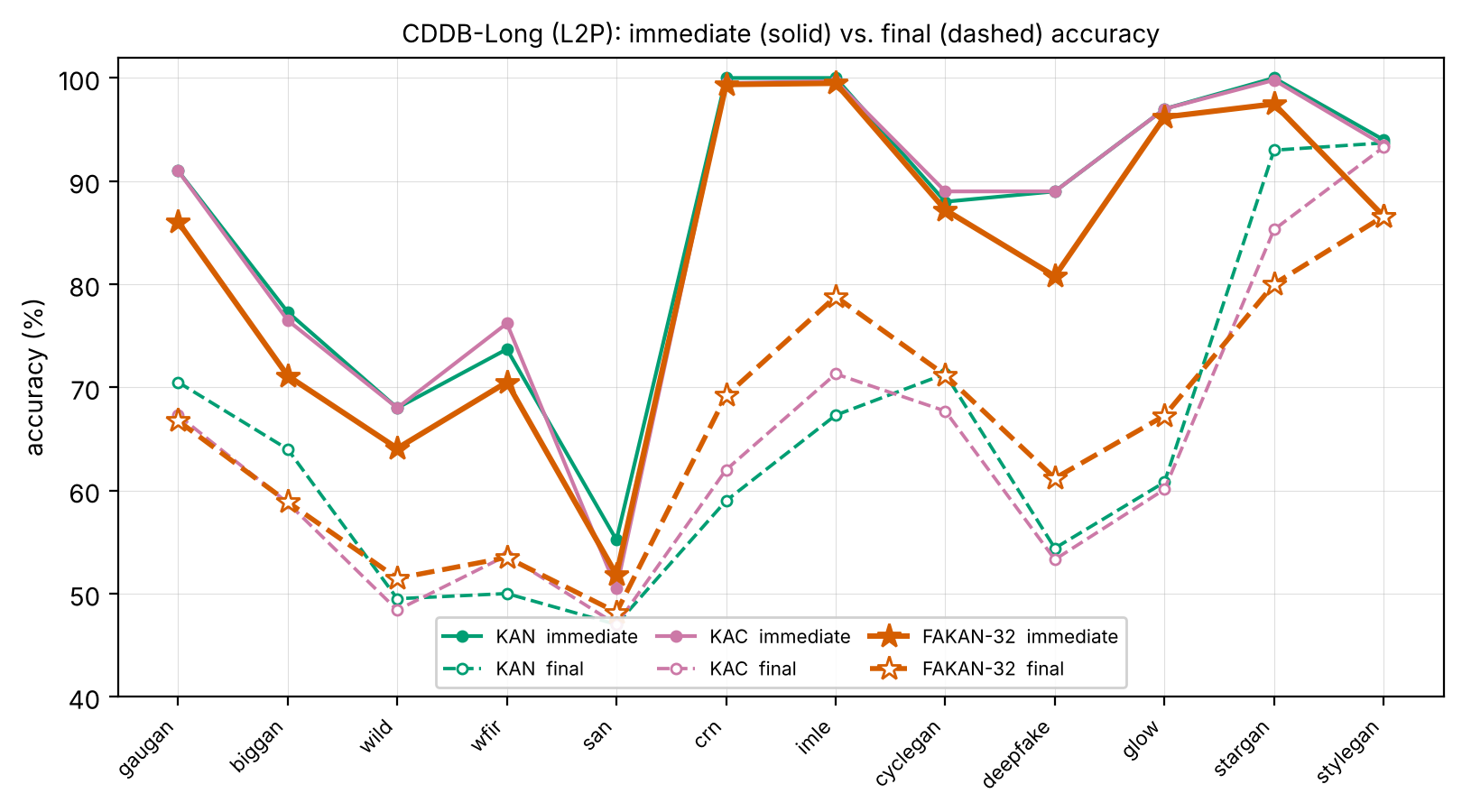}
\hfill
\includegraphics[width=0.32\textwidth]{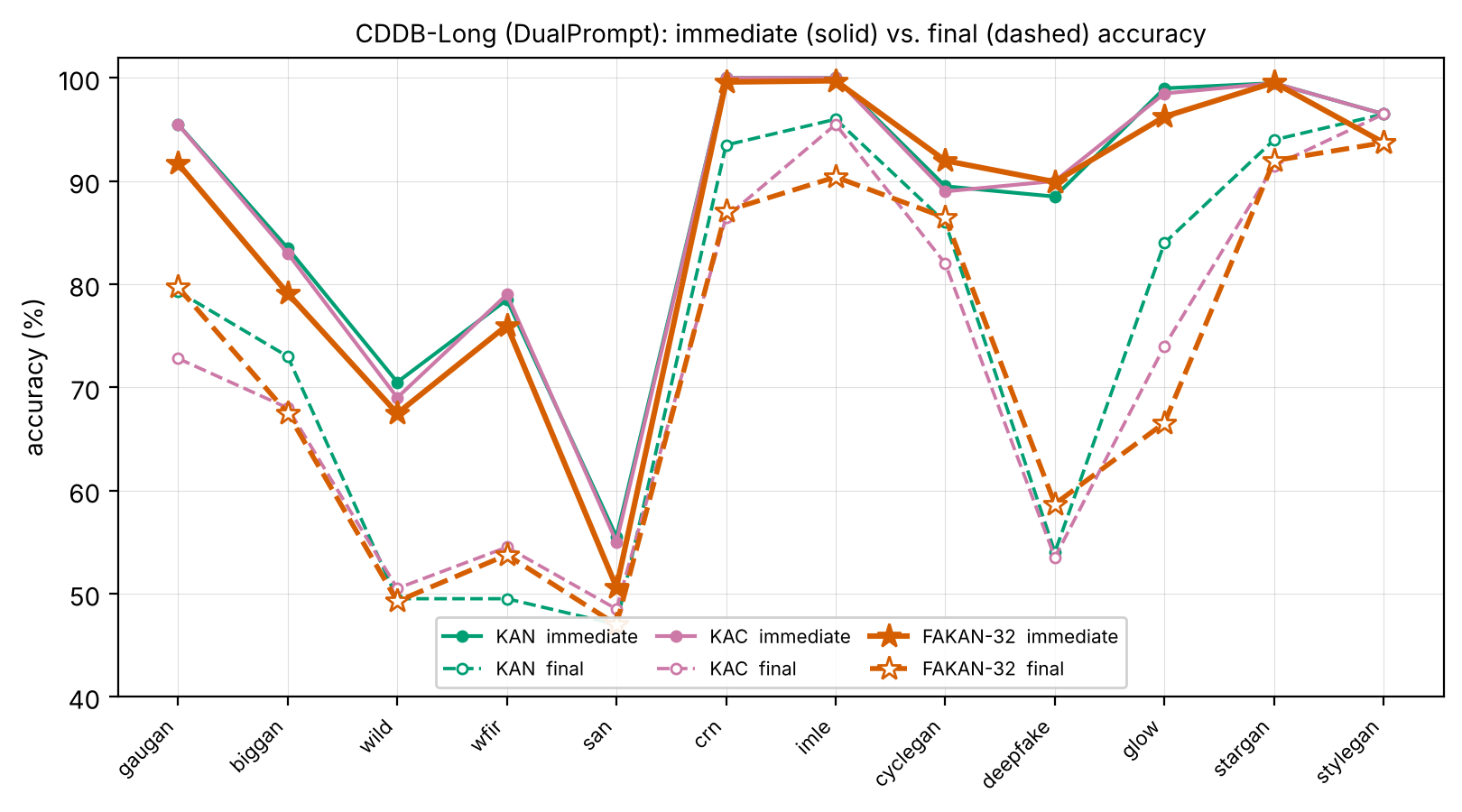}
\hfill
\includegraphics[width=0.32\textwidth]{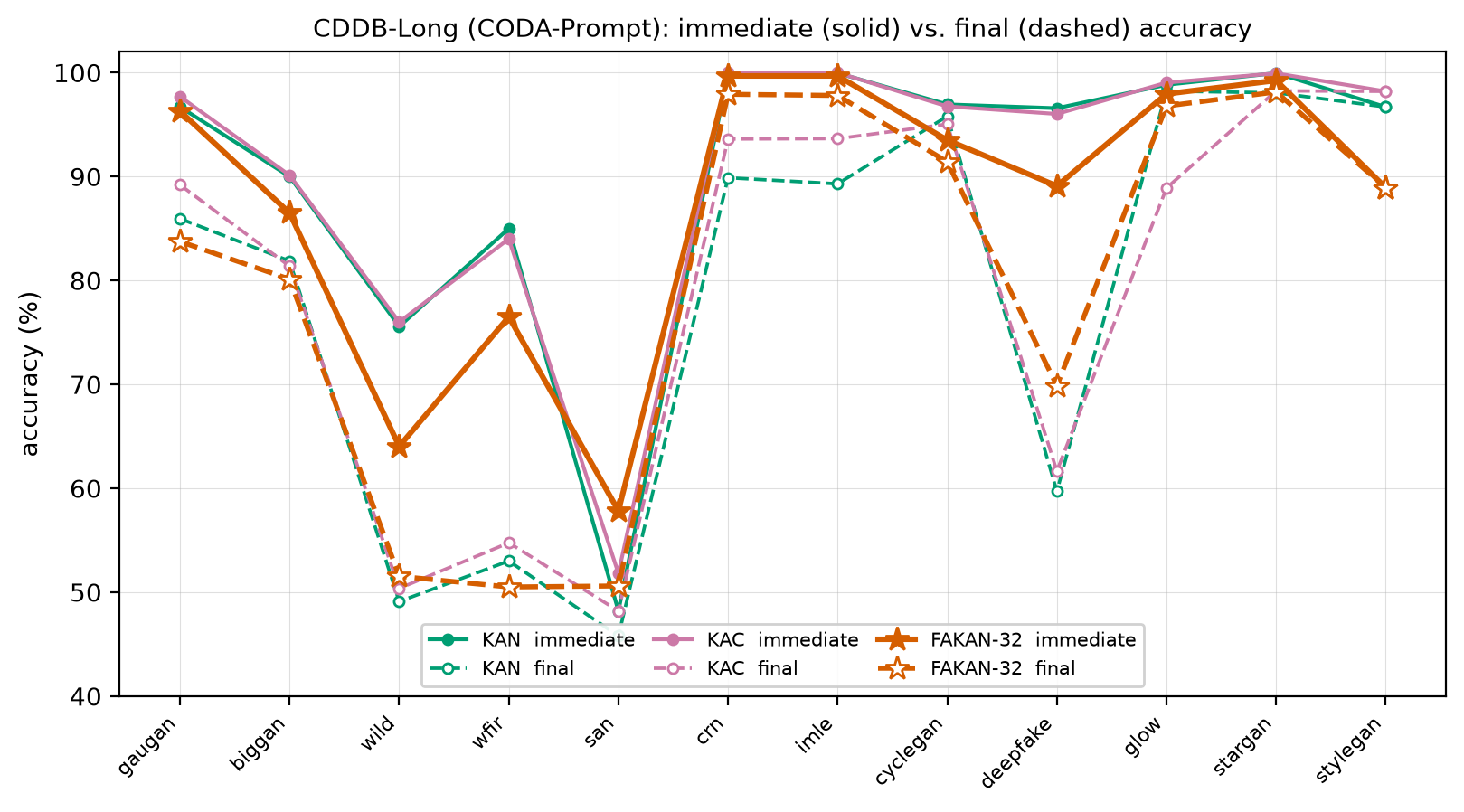}

\caption{\textbf{Immediate vs.\ final accuracy per domain on CDDB-Long},
for KAN, KAC, and FAKAN-32 under the three prompt methods (left to right:
L2P, DualPrompt, CODA-Prompt). Solid lines are accuracy immediately after
a domain is learned ($A_{j,j}$, plasticity); dashed lines are the final
model's accuracy on that domain ($A_{T,j}$). The gap between a model's
solid and dashed line is its forgetting on that domain. FAKAN-32's solid
line can sit below the baselines on recently learned domains, reflecting
more conservative adaptation, while its smaller solid--dashed gap indicates
better retention. This highlights the trade-off between adaptation to new
domains and preservation of previously learned knowledge.}

\label{fig:plasticity-cmp}
\end{figure*}

\paragraph{Retention across domains.}
Final average accuracy reflects both the retention of earlier domains
and adaptation to recently learned ones. The CDDB-Long heatmaps
(Fig.~\ref{fig:cddb-heatmap}) illustrate this trade-off: FAKAN retains
higher accuracy on the earliest domain (gaugan, $84.5$ vs.\ $72.9$),
whereas KAC performs better on the most recent domain (stylegan,
$96.7$ vs.\ $83.8$). Figure~\ref{fig:plasticity-cmp} further compares
immediate and final per-domain accuracy under all three prompt methods,
showing how FAKAN's more conservative adaptation is accompanied by
smaller losses on previously learned domains.

\subsection{Ablation \& Efficiency Analysis}
\label{sec:ablation}

With a frozen ViT-B/16 backbone (only the head trains), we evaluate
knot placement on DomainNet (six domains, $345$ shared classes, official
splits, three seeds). We compare \textbf{Expand} (uniform knots, no
anchor), \textbf{A-Uniform} (uniform knots with anchor), and
\textbf{FAKAN} (conflict-placed knots with anchor). All methods add
the same number of knots within each budget and therefore have the
same parameter count. We report accuracy (ACC, $\uparrow$) and
forgetting (FGT, $\downarrow$).

\paragraph{Effect of anchoring and knot placement.}
Adding knots without anchoring (Expand) still results in about
$16\%$ forgetting, showing that extra capacity alone does not prevent
forgetting. Anchoring sharply reduces forgetting, while conflict-based
placement reduces it further at the same accuracy and parameter count:
with $32$ knots, FAKAN and A-Uniform both achieve $37.21\%$ ACC,
but FAKAN reduces FGT from $5.10$ to $3.15$. Across budgets, FAKAN
consistently forgets less than A-Uniform; the reduction grows from
$38\%$ at $32$ knots to $61\%$ at $256$. Increasing the number of
refined dimensions has little effect at smaller budgets, although
FGT varies more at the largest budget.

\paragraph{Components of the conflict score.}
The conflict score combines squared disagreement and feature-density
overlap, $E=d^2\rho_A\rho_B$. We evaluate its two components
separately: \textit{Disagreement-only} ($E=d^2$) and
\textit{Overlap-only} ($E=\rho_A\rho_B$), keeping the remaining
procedure fixed. Accuracy remains similar ($37$--$38\%$), while
forgetting changes. Removing overlap increases FGT at every budget,
with the gap widening from $1.08$ points at $B=32$ to $2.82$ points
at $B=256$ for $128$ refined dimensions. Overlap-only is competitive
at smaller budgets but generally degrades at larger ones. These
results support combining disagreement, which identifies where
domains differ, with overlap, which restricts refinement to regions
occupied by both domains.

\begin{table}[t]
\centering
\footnotesize
\setlength{\tabcolsep}{3pt}
\begin{tabular}{l r c ccc}
\toprule
 & & & \multicolumn{3}{c}{FGT $\downarrow$} \\
\cmidrule(lr){4-6}
Method & Dims & ACC\,$\uparrow$ & Full & Disag. & Overlap \\
\midrule
\multicolumn{6}{l}{\textit{Budget $=32$ (55.2k params)}}\\
Expand    & --  & $39.48$ & $16.15$ & -- & -- \\
A-Uniform & --  & $37.21$ & $5.10$  & -- & -- \\
FAKAN     & 32  & $37.21$ & $\mathbf{3.15}$ & $4.23$ & $3.21$ \\
FAKAN     & 64  & $37.25$ & $\mathbf{3.14}$ & $4.39$ & $3.45$ \\
FAKAN     & 128 & $37.25$ & $\mathbf{3.24}$ & $4.29$ & $3.74$ \\
\midrule
\multicolumn{6}{l}{\textit{Budget $=64$ (110.4k params)}}\\
Expand    & --  & $39.37$ & $16.19$ & -- & -- \\
A-Uniform & --  & $37.81$ & $7.25$  & -- & -- \\
FAKAN     & 32  & $37.18$ & $\mathbf{3.79}$ & $5.10$ & $3.79$ \\
FAKAN     & 64  & $37.13$ & $\mathbf{3.89}$ & $5.58$ & $4.15$ \\
FAKAN     & 128 & $37.18$ & $\mathbf{3.95}$ & $5.51$ & $4.76$ \\
\midrule
\multicolumn{6}{l}{\textit{Budget $=128$ (220.8k params)}}\\
Expand    & --  & $39.31$ & $16.04$ & -- & -- \\
A-Uniform & --  & $38.22$ & $9.32$  & -- & -- \\
FAKAN     & 32  & $37.51$ & $\mathbf{4.37}$ & $5.36$ & $4.39$ \\
FAKAN     & 64  & $37.51$ & $\mathbf{4.48}$ & $6.85$ & $5.33$ \\
FAKAN     & 128 & $37.62$ & $\mathbf{4.61}$ & $7.10$ & $6.41$ \\
\midrule
\multicolumn{6}{l}{\textit{Budget $=256$ (441.6k params)}}\\
Expand    & --  & $39.06$ & $16.00$ & -- & -- \\
A-Uniform & --  & $38.15$ & $11.91$ & -- & -- \\
FAKAN     & 32  & $37.64$ & $4.66$ & $5.80$ & $\mathbf{4.60}$ \\
FAKAN     & 64  & $37.79$ & $\mathbf{5.31}$ & $7.20$ & $6.49$ \\
FAKAN     & 128 & $37.96$ & $\mathbf{5.68}$ & $8.50$ & $6.78$ \\
\bottomrule
\end{tabular}
\caption{\textbf{DomainNet ablation with a frozen ViT-B/16 backbone}
(six domains, 345 classes, three seeds). Within a budget all methods add the
same number of knots, hence the same parameters. ACC is the mean over seeds
(standard errors $\le 0.07$). The three FGT columns compare the full conflict
score $E=d^2\rho_A\rho_B$ against its disagreement-only ($d^2$) and
overlap-only ($\rho_A\rho_B$) variants; these variants apply only to FAKAN, so
Expand and A-Uniform report a single FGT under ``Full''. Dims is the number
of conflict dimensions refined. Lowest FGT per FAKAN row in bold.}
\label{tab:domainnet-ablation}
\end{table}

\paragraph{Parameter efficiency.}
Each transition adds $B$ knots, with one coefficient per class:
$B(N-1)C = 5 \times 345 \times B$ for $N=6$ domains and $C=345$.
This adds $55.2$k parameters at $B=32$ and $441.6$k at $B=256$,
only $0.06\%$--$0.51\%$ of ViT-B/16's $86$M parameters. The backbone
remains frozen, and head training uses cached features.

%% file: sec/6_conclusion.tex
\section{Conclusion}

We presented FAKAN, a conflict-driven local refinement strategy for additive spline classifiers in domain-incremental learning. At each domain transition, FAKAN uses a temporary incoming-domain probe to estimate feature-wise functional disagreement, weights it by the overlap between old and incoming feature distributions, and allocates a fixed knot budget to high-conflict intervals. Function-preserving knot insertion and support-aware anchoring enable localized adaptation while limiting unnecessary changes to existing functions.

Across DomainNet and CDDB-Long, evaluated with L2P, DualPrompt, and CODA-Prompt, FAKAN achieves the lowest peak-drop forgetting in five of the six benchmark–prompt settings while maintaining competitive final accuracy. The results also reveal a stability–plasticity trade-off: FAKAN can be more conservative on recently learned domains, but better preserves performance on previously learned ones. Matched-budget ablations further show that conflict-driven knot placement consistently reduces forgetting relative to uniform placement, with reductions increasing from 38\% to 61\% as the knot budget grows. Component-wise comparisons also demonstrate the importance of jointly considering functional disagreement and feature-distribution overlap. These findings show that selectively allocating spline capacity, rather than merely increasing it, is an effective way to improve retention in continual spline classifiers.